\documentclass[conference]{IEEEtran}
\IEEEoverridecommandlockouts
\usepackage{amsmath, amssymb,amsfonts}
\usepackage{algorithm}
\usepackage{algorithmic}
\usepackage{graphicx}
\usepackage{textcomp}
\usepackage{booktabs}
\usepackage{bm}
\usepackage{tikz}
\usetikzlibrary{shapes,arrows,positioning}
\usepackage{subcaption}
\usepackage{float}
\usepackage{adjustbox}
\usepackage{placeins}
\usepackage{stfloats}

\begin{document}
\title{Regularisation based Graph Signal Reconstruction and Explainable Spectral Clustering on Networked Systems }
\author{Jaisimha Manipatruni$^{1}$, Akhil Arava$^{1}$, Venkata Reddy Palleti$^{*}$%
\thanks{$^{1}$Jaisimha Manipatruni and Akhil Arava are PhD scholars in the Department of Chemical Engineering, Indian Institute of Petroleum and Energy, Visakhapatnam, India.}%
\thanks{$^{*}$Venkata Reddy Palleti is an associate professor in the Department of Chemical Engineering, Indian Institute of Petroleum and Energy, Visakhapatnam, India. He is the corresponding author (email: {\tt\small venkat\_palleti.che@iipe.ac.in}).}%
}

\maketitle

\begin{abstract}
Modern Water Distribution Networks(WDNs) are critical infrastructures with dynamic conditions, and state estimation of these complex distributed network systems is inherently challenging, especially with dynamic conditions such as leakages, bursts, and demand uncertainties. Sparse sensors are usually imposed due to sensor budgets of WDNs, the state estimation becomes even more challenging on complex topology networks. In this paper, we use Tikhonov Regularization, a Graph Signal Processing framework to reconstruct and estimate the pressure  signals of WDNs. The inherent sparsity of these networks is addressed by formulating a reconstruction operator $\hat{\mathbf{x}} = \mathbf{H}\,\mathbf{x}_{\mathcal{S}}$. This operator estimates the pressure of a full WDN  from sparse sensors without the need for historical data or model training. The full state estimation is further used to formulate spectral clustering with K-means to achieve District Metered Areas. Furthermore, in order to overcome the black-box nature of ML and graph clustering methods for DMA, we propose a sensor attribution framework which explains the dominant sensor influence for each DMA zone. This explainable layer bypasses computational cost and training as it relies solely on the reconstruction operator , thus providing a lightweight explainable framework. We validated this framework on two real world benchmark WDNs - Modena and L-Town and achieved reconstruction accuracies of 96\% and 93\%, respectively, thus proving the robustness on complex topological distribution networks.  
\end{abstract}
\section{Introduction}
\IEEEPARstart{M}{odern} Water Distribution Networks (WDNs) are critical infrastructures with complex network architectures. These systems can become exceedingly complex as they scale up in real world scenarios. Classic control and optimization problems in any distribution network and system often revolve around the observability of the system, and WDNs are no exception to this. Due to dynamic time varying conditions in WDNs it is a fundamental challenge to monitor the network accurately especially under uncertainties such as anomalies, demand fluctuations, and other contingencies. In order to address this challenge, researchers and engineers are consistently working in developing frameworks and methods to maximize the observability and achieve robust control schemes. However , it is important to understand that most real world systems such as WDNs, Power Distribution Networks, Communication systems, etc. face the difficulty of estimating the state. One of the ways to address these  challenges of estimating the state is through reconstruction methods . These problems are inherently termed ill-posed problems due to lack of unique solution and presence of inherent sparsity and noisy data  \cite{kabanikhin2008definitions}.  The problems which can be reconstructed from noisy or  sparse data are called inverse problems, also falling under ill posed problems \cite{jiang2020recovery}. These reconstruction problems can be handled efficiently by regularization methods, and are actively being researched in various domains like image processing , digital signals and systems , modeling of complex systems such as numerical weather models and biomedical imaging. One of the efficient ways to reconstruct systems with complex topologies is the Tikhonov regularization \cite{condat2022tikhonov}. This technique has gained traction due to its ability to reconstruct graph signals from topological features robustly without the need for model training or heavy computation. In distributed network systems with complex topologies, it is often a difficult task to coherently monitor the entire network as a whole.In order to overcome this , the networked systems like WDNs, Power and Communication Networks are usually zoned into areas. This network partitioning technique is widely used in WDNs  to partition the network into zones of interest based on operational states such as pressure, demand, flow rates, etc. This constitutes an important operational and maintenance strategy called District Metered Areas (DMA). In this work, we consider the graph signal reconstruction of WDNs with sparse sensors and reconstruct WDN pressure signals using Tikhonov regularization. We also perform DMA pressure zoning using spectral clustering method and finally propose sensor influence framework  to add explainability for DMA zoning. This offers a light weight explainability layer overcoming computationally heavy XAI methods. 
This unified approach of integrating graph signal reconstruction and spectral clustering with direct explainability makes it adoptable to real world cyber-physical systems. This further can be extended for complex critical infrastructures which need continuous monitoring with high fidelity state estimation. 
\section{Related Work}
In the fields of signal reconstruction and graph signal processing, a consistent amount of work has been done in various applications such as wireless networks, traffic congestion problems, and water distribution systems. In \cite{barros2023leak} researchers have implemented graph signal processing in distributed water systems for leak detection, showcasing applications for anomaly management. There has been consistent work in areas of DMA and WDN zoning in the literature. In \cite{nardo2016combined} the authors have used a modified clustering method for optimal DMA in Patras City, Western Greece, that showcases the scalability of graph signal processing on real water networks. The researchers in \cite{liu2024graph}, \cite{romero2016kernel},\cite{wang2025heterogeneous} have successfully implemented  machine learning models for DMA and network partitioning of complex WDNs.
However, most of the DMA research is focused on operational aspects of WDNs without emphasizing the sparsity of sensor data. Furthermore, most of the DMA and clustering methodologies  involve black box modeling lacking the explainability. In this paper, we propose the Tikhonov regularization for the reconstruction of the signal pressure of WDNs that essentially performs the full estimation of the state of the network. The formulation is not purely topological, we consider hydraulic relevant weights of the network. We further solve graph clustering on pre-computed Graph Laplacian for accurate pressure zoning which is an integral part of DMA. The computationally heavy XAI methods are replaced by a light-weight explainability by considering the weights obtained during the formulation of reconstruction operator to map the dominant sensor influence for each DMA sector. which inherently acts as an explainable layer. 
\subsection{Research Gaps and Contribution}
There have been consistent efforts in addressing the observability and operational reliability of WDNs across the research communities. However, most of the existing works focus on heavy reliance on data and training ML models as black boxes; in this work we address these gaps as : 
\begin{enumerate}
    \item  We formulate a graph signal reconstruction operator using Tikhonov regularization from sparse sensors to estimate the pressure of WDNs. This operator efficiently captures the states without the need of training models.
\item  We formulate Graph spectral clustering for  DMA zoning and validate the same on Modena and L-Town networks which showcase the robustness of the proposed framework.
\item The reconstruction operator serves in obtaining the weights of dominant sensors for sensor influence mapping as an explainable layer for DMAs.
\item The implementation and validation of the methodologies proposed  provide a proof of concept for efficient implementation on real world large scale systems with complex topologies.
\end{enumerate}

The remainder of this paper is structured as follows  : \\
Section \ref{sec:methodology} elaborates the methodology of Tikhonov Regularization and its application to WDNs and DMA partitioning of the same based on pressure zoning , we also explain the formulation of sensor attribution as explainable layer in this section. Section \ref{sec:experiments} contains an experimental setup used for implementing the proposed framework, and sections \ref{sec:results}
and \ref{sec:conclusion} provide results and a discussion and along with a conclusion.
\section{Methodology}
\label{sec:methodology}
\subsection{Graph Representation of a WDN}
\label{subsec:Graph}
We model the WDN as an undirected weighted graph $\mathcal{G}=(\mathcal{V},\mathcal{E},\mathbf{W})$  where $\mathcal{V}$ is the set of $N$ junctions and $\mathcal{E}$ the set of pipes represented as edges.
Each pipe $(i,j)$ is characterized by Hazen‑Williams resistance coefficient $r_{ij}$, which is derived from pipe length, diameter, and roughness.
The weight matrix $\mathbf{W}\in\mathbb{R}^{N\times N}$ is defined by conductance as below:
\begin{equation}
w_{ij} = \begin{cases}
1/r_{ij}, & (i,j)\in\mathcal{E}\\
0, & \text{otherwise}.
\end{cases}
\end{equation}
The degree matrix is given by  $\mathbf{D}=\operatorname{diag}(\sum_j w_{ij})$  and the combinatorial graph Laplacian is given by  $\mathbf{L}=\mathbf{D}-\mathbf{W}$ .
Here, the nature of $\mathbf{L}$  is symmetric and positive semi definite.
The eigen decomposition $\mathbf{L}=\mathbf{U}\boldsymbol{\Lambda}\mathbf{U}^{\top}$ gives us  the graph Fourier basis and the columns of $\mathbf{U}$ are the graph eigen vectors, and the diagonal elements $\lambda_1\leq\lambda_2\leq\cdots\leq\lambda_N$ represent the frequencies.
The second smallest eigenvalue $\lambda_2$ gives the connectivity of the graph and quantifies how well the graph is connected .

\subsection{Sensor Configuration}
Let $\mathcal{S}\subset\mathcal{V}$ be the set of $S=|\mathcal{S}|$ sensor nodes, chosen a priori .
Define  mask $\mathbf{M}\in\{0,1\}^{S\times N}$ with $M_{j,i}=1$ if node $i$ is the $j$‑th sensor, and $0$ otherwise.
At any discrete time $t$, the observed data are the pressure readings at the sensor nodes, $\mathbf{x}_{\mathcal{S},t}\in\mathbb{R}^{S}$.
The objective of this is to  estimate the full pressure vector $\mathbf{x}_t\in\mathbb{R}^{N}$ from sparse set of sensors.
The sensor configuration is done randomly to establish the robustness of reconstruction; however, the tested frameworks can be implemented with sparse set of optimal sensors which is not covered in this paper.
\subsection{Random Sensor Placement Formulation (Probabilistic Approach)}

When sensors are deployed randomly, rather the network performance shifts from an optimization problem to a probabilistic evaluation . Assuming a budget of $k$ sensors distributed  randomly across a WDN containing $N$ junctions, the probability of detecting a localized event (such as a leak, contamination or pipe burst) can be modeled using a hyper geometric distribution \cite{harkness1965properties}. 

Let $m$ represent the number of nodes  impacted by the event, and the mathematical formulation for the probability of successful detection, $P(\text{Detection})$, is given as:

\begin{equation}
P(\text{Detection}) = 1 - \frac{\binom{N-m}{k}}{\binom{N}{k}}
\end{equation}

Where:
\begin{itemize}
    \item $N$ is the total number of available nodes in the WDN.
    \item $k$ is the fixed sensor budget (number of sensors randomly deployed).
    \item $m$ is the number of nodes within the impact or containment zone of the event.
    \item $\binom{N}{k}$ represents the total possible combinations for distributing the budget $k$ across the network.
    \item $\binom{N-m}{k}$ represents the number of  unsuccessful combinations in which all $k$ sensors are deployed completely outside the impacted area.
\end{itemize}

\subsection{Tikhonov Regularization on Graphs}
\label{subsec:tikhonov}

We reconstruct the pressure signals of a WDN  from the sparse sensor readings by  considering the smoothness of the signal over the WDN  network.
Consider a signal $\mathbf{x}\in\mathbb{R}^N$ defined on the graph , the Laplacian quadratic form is given by 
\begin{equation}
\mathbf{x}^{\top}\mathbf{L}\,\mathbf{x} = \frac{1}{2}\sum_{i,j} w_{ij}(x_i - x_j)^2
\end{equation}
penalizes  differences across edges with large weight $w_{ij}=1/r_{ij}$.
Assuming that the true pressure is smooth on  WDN , we combine this spatial form  with a least squares  term to obtain the Tikhonov  regularization on graphs :
\begin{equation}
\min_{\mathbf{x}} \; \|\mathbf{M}\mathbf{x} - \mathbf{x}_{\mathcal{S},t}\|_2^2 \;+\; \gamma\, \mathbf{x}^{\top}\mathbf{L}\mathbf{x}.
\label{eq:tikhonov}
\end{equation}
The parameter $\gamma>0$ balances fidelity  to the $S$ sensor measurements $\mathbf{x}_{\mathcal{S},t}$ against signal smoothness.  
Problem (\ref{eq:tikhonov}) is convex and is represented as  closed form linear solution \cite{condat2022tikhonov}
\begin{equation}
\hat{\mathbf{x}}_t = \mathbf{H}\,\mathbf{x}_{\mathcal{S},t},\qquad
\mathbf{H} = \bigl(\mathbf{M}^{\top}\mathbf{M} + \gamma \mathbf{L}\bigr)^{-1}\mathbf{M}^{\top},
\label{eq:H}
\end{equation}
where $\mathbf{H}\in\mathbb{R}^{N\times S}$ is the reconstruction operator.
 $\mathbf{H}$ depends  on the graph laplacian  $\mathbf{L}$, the sensor locations encoded in $\mathbf{M}$ and the scalar $\gamma$ .
Consequently, $\mathbf{H}$ is computed once and then reused for all other steps.
Hence , reconstructing the full pressure from a new measurement vector requires only a single matrix vector multiplication.
Algorithm~\ref{alg:tikhonov} summarizes the  procedure.

\begin{algorithm}[t]
\caption{Tikhonov-Regularized Graph Signal Reconstruction}
\label{alg:tikhonov}
\begin{algorithmic}[1]
\REQUIRE Laplacian $\mathbf{L} \in \mathbb{R}^{N \times N}$, sensor mask $\mathbf{M} \in \{0,1\}^{S \times N}$, measurement $\mathbf{x}_{\mathcal{S}} \in \mathbb{R}^S$
\ENSURE Reconstructed signal $\hat{\mathbf{x}} \in \mathbb{R}^N$

\STATE Compute $\lambda_2$, the second smallest eigenvalue of $\mathbf{L}$.
\STATE Set $\gamma \gets 1/\lambda_2$ (or $\gamma \gets 1.0$ if $\lambda_2 < 10^{-8}$).
\STATE Form $\mathbf{A} \gets \mathbf{M}^{\top}\mathbf{M} + \gamma \mathbf{L}$.
\STATE Solve $\mathbf{A} \mathbf{H} = \mathbf{M}^{\top}$ for $\mathbf{H} \in \mathbb{R}^{N \times S}$.
\STATE Return $\hat{\mathbf{x}} \gets \mathbf{H}\,\mathbf{x}_{\mathcal{S}}$.
\end{algorithmic}
\end{algorithm}

\textbf{}
We adopt a spectral rule based on  algebraic connectivity  $\gamma = 1/\lambda_2$.
This scaling ensures that the smoothness penalty is on the same order as the data term, independent of the network size, and requires only the Laplacian eigenvalues.
\subsection{Ground Truth Pressure Data for Evaluation}
The framework does not require real pressure data for training, but to evaluate reconstruction accuracy, we may need a ground truth.  
We generate the ground truth data using EPANET hydraulic simulator. We generate an extended period simulation for 24 hours on the water distribution networks and obtain the data. The pressure data from the WDNs act as ground truth to validate the reconstruction accuracy. 
\subsection{DMA Partitioning via Spectral Clustering}
\label{sec:dma}
District Metered Areas (DMAs) are zones that simplify WDNs  management and anomaly management.
The graph Laplacian $\mathbf{L}$ naturally relates to  the pipe connectivity, we can obtain  DMAs directly from the water distribution network topology without hydraulic simulations.
We employ spectral clustering\cite{nardo2017weighted} to perform DMA zoning of WDNs :
the first $k$ nontrivial eigenvectors of $\mathbf{L}$ are calculated , and each node $i$ is represented by its corresponding row in $\mathbf{U}_k \in \mathbb{R}^{N\times k}$.
A simple $k$-means clustering of these rows group the strongly connected junctions into $k$ DMAs.
This method is purely graph based  and uses only the pipe incidence, without the need of any historic data. 

Once the DMAs are defined, the reconstructed pressure field $\hat{\mathbf{x}}_t$ (Eq.~\ref{eq:H}) helps us to obtain the average pressure of the zones in the WDN.
For a DMA $\mathcal{C}_m$, the average reconstructed pressure
\begin{equation}
\bar{p}_m(t) = \frac{1}{|\mathcal{C}_m|} \sum_{i\in\mathcal{C}_m} \hat{x}_{i,t}
\end{equation}
is computed  from the observer output and can be compared with ground truth averages (obtained from EPANET EPS Simulation) to verify that the reconstruction preserves regional pressure levels.
The sensor influence maps further indicate which sensors dominate each DMA, supporting sensor maintenance decisions.
Thus spectral DMA design integrates perfectly with the GSP reconstruction and explainability layers.

\begin{algorithm}[t]
\caption{Spectral DMA Partitioning}
\label{alg:dma}
\begin{algorithmic}[1]
\REQUIRE Laplacian $\mathbf{L}\in\mathbb{R}^{N\times N}$, number of DMAs $k$
\ENSURE DMA labels $\ell_i \in \{1,\dots,k\}$ for each node $i$

\STATE Compute eigenvectors $\mathbf{u}_2,\mathbf{u}_3,\dots,\mathbf{u}_{k+1}$ corresponding to the $k$ smallest non‑zero eigenvalues of $\mathbf{L}$.
\STATE Form matrix $\mathbf{U}_k = [\mathbf{u}_2\;\mathbf{u}_3\;\cdots\;\mathbf{u}_{k+1}] \in \mathbb{R}^{N\times k}$.
\STATE Run $k$-means on the rows of $\mathbf{U}_k$ to obtain cluster labels $\ell_i$.
\STATE \textbf{return} $\ell_1,\dots,\ell_N$.
\end{algorithmic}
\end{algorithm}
\subsection{Sensor Attribution as Explainability Layer }
\label{sec:xai}

The linear observer shown in  Equation \ref{eq:H} provides us the exact sensor attribution at every node in WDN ,because each reconstructed value is a weighted sum of the sensor :
\begin{equation}
\hat{x}_i = \sum_{j=1}^{S} H_{i,j}\,x_{\mathcal{S},j}.
\end{equation}
Therefore, the $j$-th column of $\mathbf{H}$  gives the sensor influence  of sensor $j$ .
These maps act as  explainable layer  for dominant sensor influence without an training cost

For a DMA $\mathcal{C}_m$ (Section~\ref{sec:dma}), we aggregate the absolute sensor contributions as
\begin{equation}
\Phi_{m,j} = \sum_{i \in \mathcal{C}_m} |H_{i,j}|,
\qquad
\widetilde{\Phi}_{m,j} = \frac{\Phi_{m,j}}{\sum_{j=1}^{S} \Phi_{m,j}}.
\end{equation}
The normalized value  $\widetilde{\Phi}_{m,j}$ tells what fraction of the total sensor influence on DMA $m$ comes from sensor $j$.
The sensor with the largest $\widetilde{\Phi}_{m,j}$ is the most dominant sensor for that particular  DMA.
Thus a light weight explainable layer is added to explain the sensor influence directly from linear observer $\hat{\mathbf{x}} = \mathbf{H}\,\mathbf{x}_{\mathcal{S}}$ without computationally heavy SHAP models.

\section{Experimental Setup}
\label{sec:experiments}

\subsection{Water Distribution Networks}
Two real-world WDNs are used: \textbf{Modena} (268 junctions, 317 pipes) and \textbf{L‑Town} (largest connected component, $\approx 700$ junctions and $\approx 900$ pipes). Topologies are parsed from their EPANET files, and graphs are built with edge weights.The graph Laplacian $\mathbf{L}$ is formed.

\subsection{Tikhonov Reconstruction from Sparse Sensors}
The reconstruction operator $\mathbf{H}$ is computed via Tikhonov regularization on the graph (Eq.~\ref{eq:H}) with the $\gamma = 1/\lambda_2$ , for Modena and L-Town the sensors are chosen randomly with budget  $S=5$ . The chosen sensors provide us sparse set of data with limited sensor budget.  At each time step, the full pressure vector is estimated as $\hat{\mathbf{x}}_t = \mathbf{H}\,\mathbf{x}_{\mathcal{S},t}$. The choice of sensors can be done after finding out optimal sensor locations , but this is beyond the scope of this paper.

\subsection{Ground‑Truth Pressure Data for validation}
Ground‑truth pressures are generated by a 24‑hour extended‑period simulation (EPS) using the EPANET solver accessed through the WNTR package. The simulation outputs $\mathbf{X}_{\text{true}} \in \mathbb{R}^{N\times 24}$, sampled hourly. This ground truth data are used to validate the reconstruction accuracy of the algorithm implemented.

\subsection{DMA Partitioning of WDNs }
District Metered Areas are obtained by spectral clustering on the first $k$ non trivial eigenvectors of $\mathbf{L}$ (Algorithm~\ref{alg:dma}). The $k$-means algorithm groups the nodes into $k$ number of DMAs purely based on their eigen coordinates. For each DMA, the average normal and reconstructed pressures are obtained  to evaluate the reconstruction accuracy in the DMA.
To evaluate the spectral clustering stability node level silhouette scores are calculated for both networks. The silhouette profile of a DMA reveals the structural nature of WDN and how well the particular node fits into a cluster \cite{rousseeuw1987silhouettes}.
\subsection{Dominant Sensor per DMA as  Explainability Layer}
\label{sec:xai}

The linear observer $\hat{\mathbf{x}} = \mathbf{H}\,\mathbf{x}_{\mathcal{S}}$ (Eq.~\ref{eq:H}) makes every reconstructed pressure an exact weighted sum of the sensor readings:
\begin{equation}
\hat{x}_i = \sum_{j=1}^{S} H_{i,j}\,x_{\mathcal{S},j}.
\end{equation}
Given a DMA partition $\mathcal{C}_1,\dots,\mathcal{C}_k$ (Section~\ref{sec:dma}), we define the total influence of sensor $j$ on DMA $\mathcal{C}_m$ as
\begin{equation}
\Phi_{m,j} = \sum_{i \in \mathcal{C}_m} |H_{i,j}|,
\qquad
\widetilde{\Phi}_{m,j} = \frac{\Phi_{m,j}}{\sum_{j=1}^{S} \Phi_{m,j}}.
\end{equation}
The normalized share $\widetilde{\Phi}_{m,j}$ is the fraction of the total sensor influence on DMA $m$ that comes from sensor $j$.
The sensor with the largest $\widetilde{\Phi}_{m,j}$ is the \textbf{dominant sensor} for that DMA.

This explanation is a glass ‐ box: it does not require a surrogate model, no training, and no additional optimization.
It tells the operator at a glance which physical sensor drives the pressure estimate of each zone.  The evaluation is done on Modena and L-Town WDNs , for both networks, the DMA partition was obtained by spectral clustering ($k=5$) and the reconstruction operator $\mathbf{H}$ was computed as described in Section~\ref{subsec:tikhonov}
\section{Results and Discusions}
\label{sec:results}

\subsection{Pressure Signal Reconstruction}
The WDN pressure signals were reconstructed using Tikhonov regularization as explained in the methodology section. 
The Modena Network was successfully reconstructed with average accuracy of 96 \% and L-Town with 93\% 
\begin{figure}[htbp]
  \centering
  \begin{subfigure}[b]{\columnwidth}
    \centering
    \includegraphics[width=\linewidth]{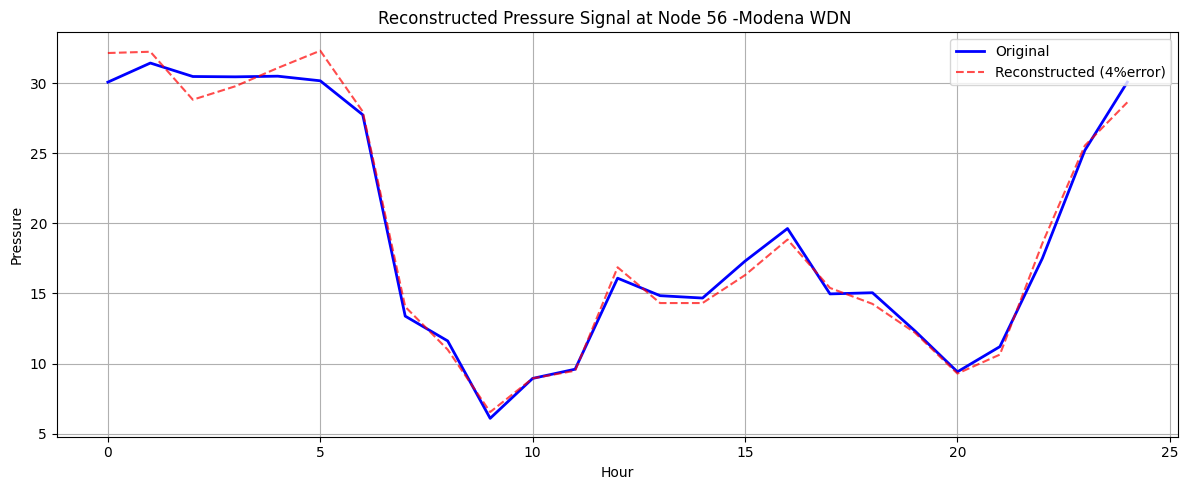}
    \caption{Modena Network}
    \label{fig:modena}
  \end{subfigure}
  \vspace{4pt}  
  \begin{subfigure}[b]{\columnwidth}
    \centering
    \includegraphics[width=\linewidth]{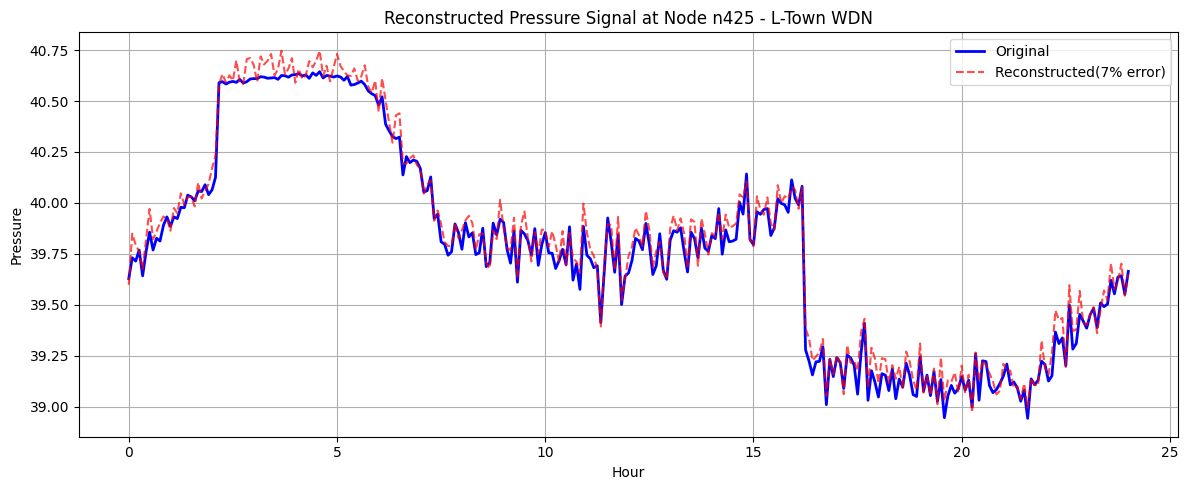}
    \caption{L‑Town Network}
    \label{fig:ltown}
  \end{subfigure}
  \caption{Pressure signal reconstruction using Tikhonov graph regularization: (a) Modena Network, (b) L‑Town Network.}
  \label{fig:pressure}
\end{figure}
The reconstruction of pressure signals are successfully reconstructed for both the WDNs and are validated across the original pressure signal data obtained from 24 hrs EPS simulations.
\begin{table}[htbp]
\centering
\caption{Reconstruction Metrics of WDNs}
\label{tab:errors}
\small
\setlength{\tabcolsep}{4pt}
\begin{tabular}{@{}lcccc@{}}
\toprule
\textbf{Network} & \textbf{RMSE (psi)} & \textbf{NRMSE (\%)} & \textbf{MAPE (\%)} & \textbf{Rec.\ Err.\ (\%)} \\
\midrule
Modena  & 1.90 & 3.79 & 3.00 & 4.00 \\
L‑Town  & 3.90 & 7.80 & 7.54 & 7.00 \\
\bottomrule
\end{tabular}
\end{table}

Table~\ref{tab:errors} describe the reconstruction errors for Modena and L‑Town.
The data‑free observer achieves a mean absolute percentage error (MAPE) of 4.0\% on Modena (optimal sensors) and 7.0\% on L‑Town (random sensors), corresponding to an overall accuracy above 93\% in both cases.
The RMSE(psi) gives us insight into the precision, and the appreciable MAPE and NRMSE values signify that the reconstruction was performed accurately. 
These results confirm that the Tikhonov regularization based on model  with the spectral rule $\gamma = 1/\lambda_2$ provided reliable pressure estimates without any training cost.
\subsection{DMA of WDN Networks}
The DMA of Modena network and L-Town network are obtained successfully by graph clustering method as discussed in \ref{alg:dma} . 
The DMA partitioning is done in pressure zones and their corresponding reconstruction pressures are mentioned. 
\begin{figure*}[t]
  \centering
  \captionsetup[subfigure]{font=footnotesize, skip=2pt}
  \captionsetup{font=footnotesize, skip=4pt}

  \begin{subfigure}[t]{0.48\textwidth}
    \centering
    \includegraphics[width=\linewidth]{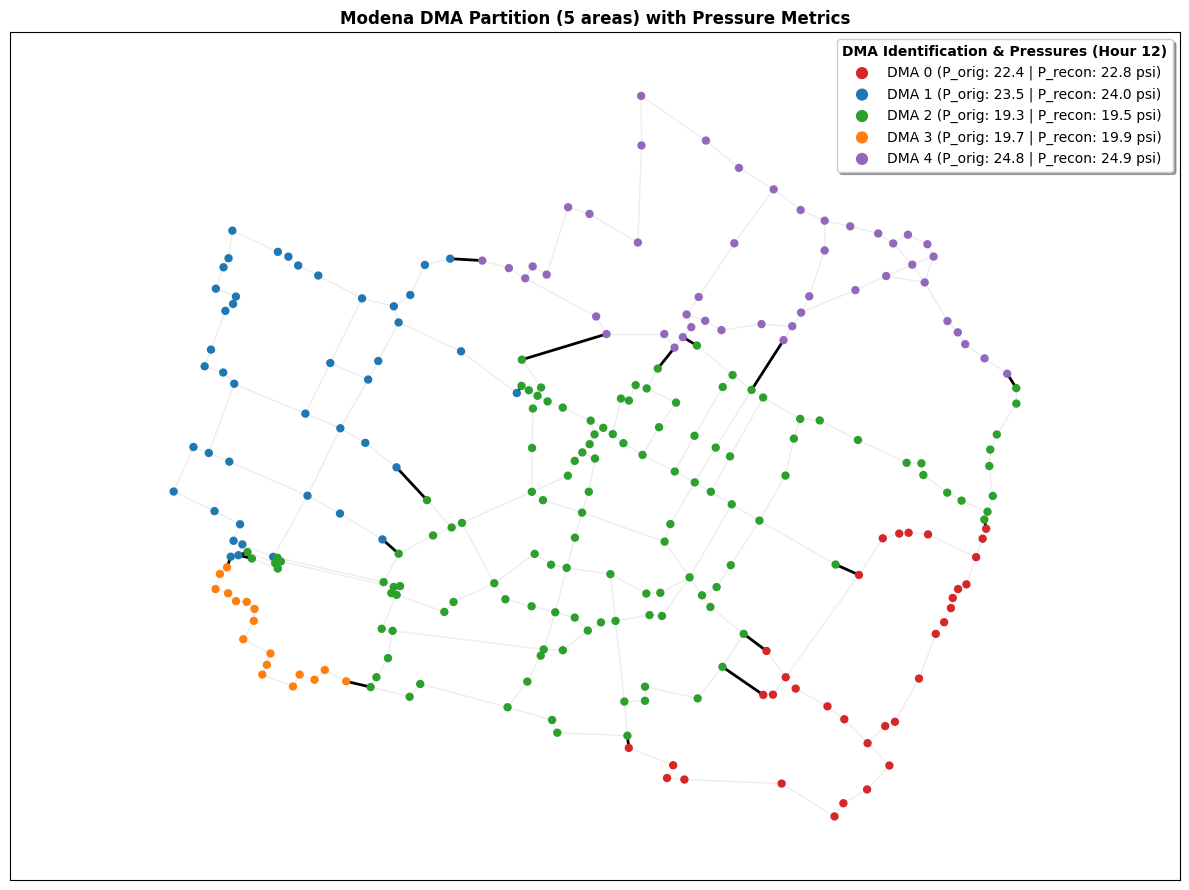}
    \caption{Modena}
  \end{subfigure}
  \hfill
  \begin{subfigure}[t]{0.48\textwidth}
    \centering
    \includegraphics[width=\linewidth]{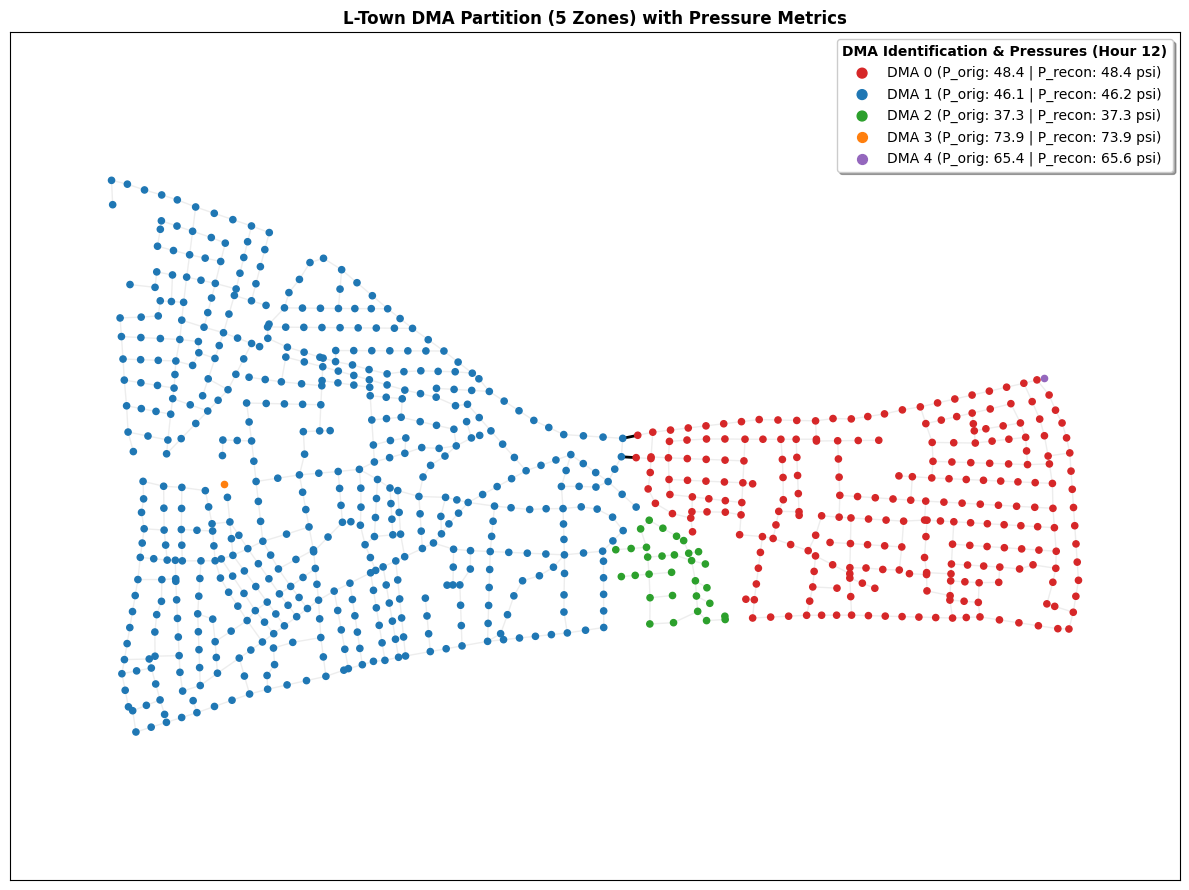}
    \caption{L‑Town}
  \end{subfigure}

  \caption{District Metered Area (DMA) design using graph clustering.}
  \label{fig:dma_results}
\end{figure*}

\begin{figure*}[b]
  \centering
  \includegraphics[width=0.85\textwidth]{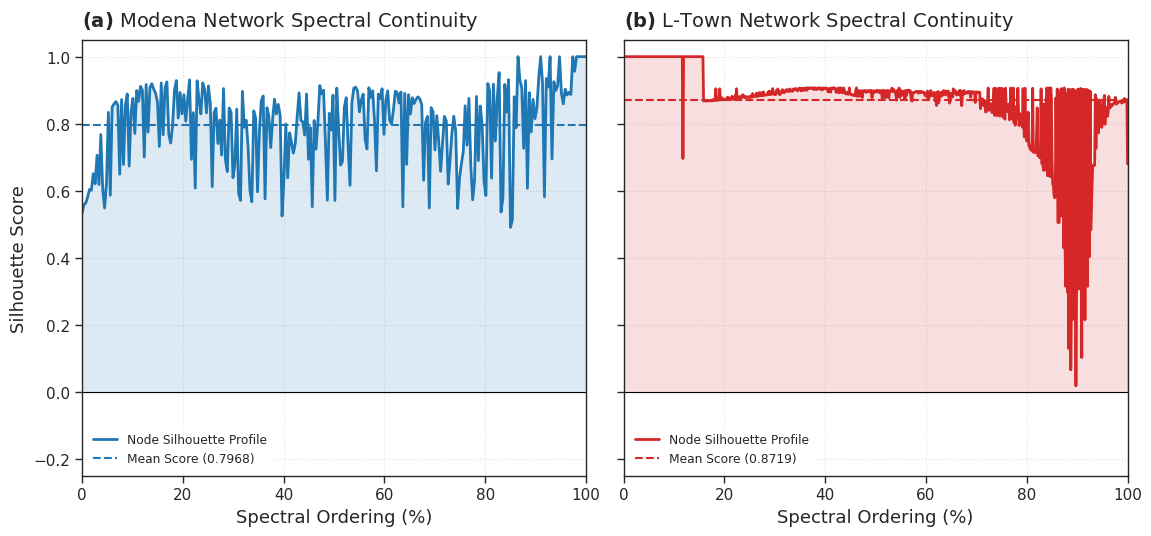}
  \caption{Node-level silhouette profiles sorted by relative spectral ordering for (a) Modena and (b) L-Town Networks.}
  \label{fig:spectral_continuity}
\end{figure*}
Figure \ref{fig:spectral_continuity} describes the silhouette profiles of node level of both networks by their relative spectral ordering.  (a) shows that the structure of Modena maintains a high clustering stability throughout the spectrum with a mean score of 0.7968. In contrast, (b) reveals sharp, localized drops in the silhouette profile of L-Town, indicating the highly looped structure of the network with a mean silhouette score of 0.8719. \\
These scores provide us with crucial information on DMA clustering which is formulated from calculated Laplacian as described in section  \ref{subsec:Graph}
\subsection{Sensor Influence Maps as Explainability Layer}
\begin{figure}[htbp]                          
  \centering
  \captionsetup[subfigure]{font=footnotesize, skip=2pt}
  \captionsetup{font=footnotesize, skip=4pt}
  
  \begin{subfigure}[t]{\linewidth}
    \centering
    \includegraphics[width=\linewidth, trim=0 5 0 5, clip]{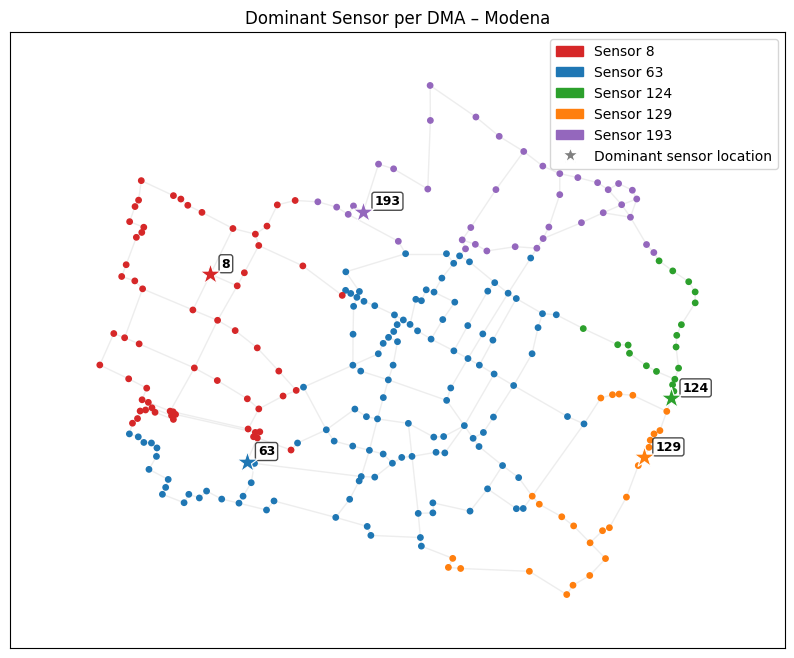}
    \caption{Modena}
  \end{subfigure}
  \hfill
  \begin{subfigure}[t]{\linewidth}
    \centering
    \includegraphics[width=\linewidth, trim=0 5 0 5, clip]{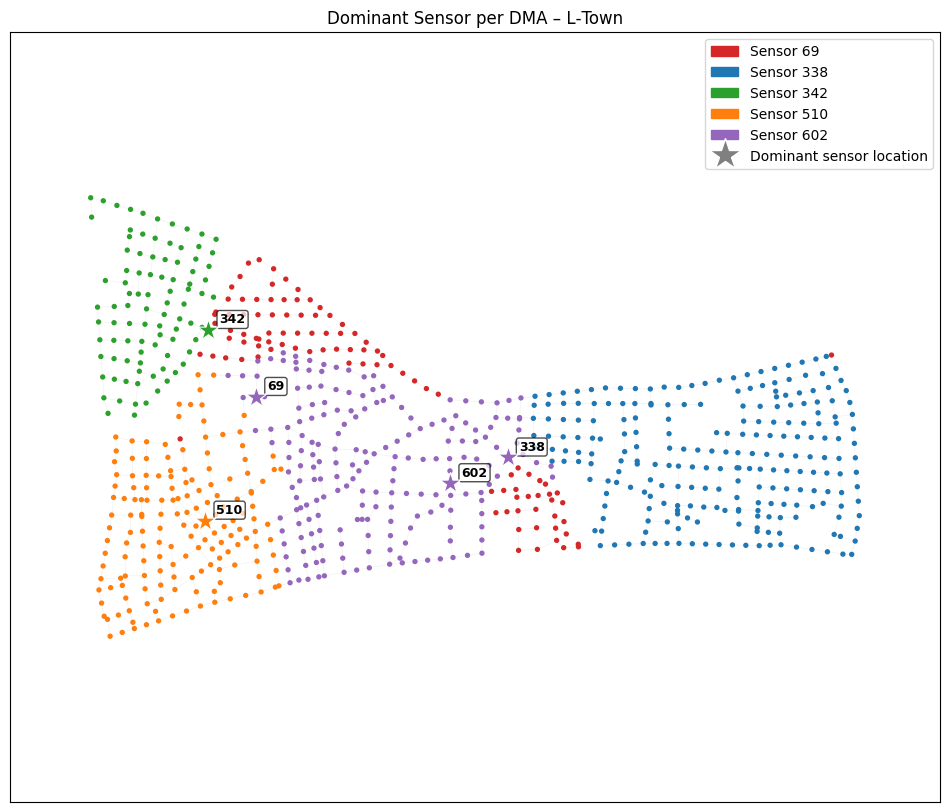}
    \caption{L-Town}
  \end{subfigure}
  
  \caption{Sensor influence and dominant sensor maps.}
  \label{fig:sensor_influence_stack}
\end{figure}

For both networks, the DMA partition was obtained by spectral clustering ($k=5$) and the reconstruction operator $\mathbf{H}$ was computed as described in Section~\ref{subsec:tikhonov}.
 Normalized sensor weights  $\widetilde{\Phi}_{m,j}$ are visualized as heat maps.
The network maps are colored according to the dominant sensor of each DMA, providing an immediately interpretable and explainable summary of the dominant sensors in each DMA cluster.\\
This provides us with an explanation directly from the reconstruction operator without the need of training a model, the reconstruction operator weights here are directly mapped as an aggregate as described in \ref{sec:xai}\\
The Figure  \ref{fig:sensor_influence_stack} acts as an explainable map of dominant sensor influence in each DMA of WDNs taken. The explainability of the dominant sensor influence directly implies the importance of sensor locations in DMA operation and associated management.  

\FloatBarrier


\section{Conclusion and Future Work}
\label{sec:conclusion}
In this paper, we have presented a comprehensive Graph Signal Processing framework for pressure signal reconstruction and  full network state estimation using Tikhonov regularization method. The proposed methodology addresses the fundamental challenge of full network state estimation from sparse sensors, which is inherently classified as an ill-posed problem. The Tikhonov regularization and Laplacian approach provides us with a robust reconstruction operator for full state estimation without the need for training models. In addition, the graph Laplacian has been used for spectral clustering, in order to partition the network into pressure zones as a DMA solution for WDNs. The reconstruction operator provides us the weights to evaluate most dominant sensors in each DMA , which acts as a light weight explainable layer by passing heavy computational cost of existing XAI methods.  The proposed frameworks were validated on Modena and L-Town WDNs with reconstruction accuracy of 96\% and 93\% respectively. These results showcase the robustness of the framework in WDNs with complex topologies .
The future work would include considering dynamic nonlinearities of WDNs and formulating full state reconstruction and estimation under anomalies and uncertainties. 
The future scope also includes considering optimal sensors for sparse data collection and formulating physics informed graph signal reconstruction for larger and complex networks not limited to WDNs but also considering Communication networks, Power systems and Traffic Networks with varied topologies , thus providing a blueprint for graph signal based approaches for networked systems monitoring and control.

\bibliographystyle{IEEEtran}
\bibliography{IEEEfull,ICC}
\end{document}